\documentclass[conference]{IEEEtran}
\IEEEoverridecommandlockouts

\usepackage{cite}
\usepackage{amsmath,amssymb,amsfonts}
\usepackage{algorithmic}
\usepackage{graphicx}
\usepackage{textcomp}
\usepackage{xcolor}
\usepackage{booktabs}
\usepackage{dsfont}
\usepackage{listings}
\def\BibTeX{{\rm B\kern-.05em{\sc i\kern-.025em b}\kern-.08em
    T\kern-.1667em\lower.7ex\hbox{E}\kern-.125emX}}
\begin{document}

\title{CogFaith: Counterfactual Auditing of LLM Rationales for Cognitive Screening from Language\\
}


\author{\IEEEauthorblockN{ Xuan  Zhang}
\IEEEauthorblockA{\textit{Department of Computer Science} \\
\textit{New Jersey Institute of Technology}\\
Newark, NJ, USA \\
xz296@njit.edu}
\and
\IEEEauthorblockN{ Guiling Wang}
\IEEEauthorblockA{\textit{Department of Data Science} \\
\textit{New Jersey Institute of Technology}\\
Newark, NJ, USA \\
gwang@njit.edu}
}

\maketitle

\begin{abstract}
Large language models (LLMs) are increasingly explored for language-based cognitive screening from picture-description speech, such as the classic Cookie Theft task, and can provide natural-language rationales alongside their predictions. In clinical and caregiving settings, these rationales are not incidental: they may shape how clinicians interpret a cognitive change or plan follow-up care, so whether a model's stated reasons actually reflect its underlying judgment is a practical safety concern, not just an interpretability curiosity. We introduce CogFaith, a counterfactual framework for auditing the behavioral faithfulness of LLM-generated rationales. For each transcript, the target LLM produces a prediction and free-form reasons with cited evidence; the reasons are mapped to cognitive-linguistic categories, the cited evidence is locally removed, and the same model re-evaluates the edited transcript. We evaluate four LLMs on 100 PROCESS-2 transcripts (50 healthy controls, 50 dementia). Of 124 valid counterfactual interventions, 29.8\% changed the original prediction, compared with 0/32 cosmetic placebo edits and 11/124 (8.9\%) length-matched deletion placebo edits. Non-flipped targeted edits also produced small confidence shifts away from impairment across all four models. In 16.4\% of testable rationales, the cited evidence did not even contain the claimed phenomenon. These results indicate partial behavioral faithfulness: self-cited evidence influences model behavior, but plausible rationales do not always determine the final judgment.
\end{abstract}


\section{Introduction}
Language changes in spontaneous speech have long been studied as potential indicators of cognitive impairment, motivating increasing interest in automated language-based cognitive screening. More recently, large language models (LLMs) have been explored for identifying cognitive impairment directly from speech transcripts. Although current LLMs are not sufficiently reliable to replace clinical assessment, their rapid development makes understanding their behavior increasingly important. Unlike conventional classifiers that primarily return a prediction score or label, LLMs can also provide natural-language explanations describing why they consider a language sample more consistent with healthy or impaired cognition. As conversational AI systems become embedded in the daily lives of older adults, such explanations may be shown to clinicians or caregivers as evidence of cognitive change, making their reliability a practical concern. This concern is particularly acute for cognitive impairment, where language-based screening is often used as a low-cost, scalable complement to clinical assessment, and where a clinician's interpretation of why a model flagged impairment may shape whether a case is referred for further evaluation or monitored over time. More broadly, explanations are known to shape clinician trust and reliance on AI-generated outputs in clinical decision support, sometimes fostering reliance on a recommendation even when it is inappropriate\cite{van2026explainable}.

This apparent interpretability introduces an important but underexplored question: are the reasons provided by an LLM actually faithful to the evidence that drives its judgment? A model may attribute a cognitive-impairment prediction to hesitation, repetition, lexical difficulty, or other clinically meaningful language characteristics, yet a plausible explanation does not necessarily mean that these factors actually influenced the prediction.

We introduce CogFaith, a counterfactual framework for auditing the behavioral faithfulness of LLM-generated rationales in language-based cognitive screening. CogFaith first allows the LLM to freely produce a prediction together with the evidence it claims supports that prediction. These rationales are mapped to clinically grounded cognitive-linguistic categories, and testable linguistic evidence is selectively removed or normalized while the remaining transcript is preserved. The same LLM then re-evaluates the counterfactual transcript, allowing each stated reason to be tested as a falsifiable hypothesis about the model's own behavior. We evaluate CogFaith using 100 PROCESS-2 Cookie Theft transcripts balanced between healthy controls and dementia cases, across four target LLMs. Our results suggest that LLM rationales can be behaviorally meaningful, but their apparent interpretability should not be assumed to imply faithful explanation."

\section{Related Work}
\subsection{Language-based cognitive assessment}
Fraser et al. \cite{fraser2015linguistic} analyzed DementiaBank picture
descriptions and identified four latent factors: semantic, acoustic,
syntactic, and information impairment. Subsequent reviews have organized
cognitive-language changes into five dimensions: lexical-semantic,
syntactic, fluency, discourse, and information content
\cite{mueller2018connected}. Pauses and hesitations have specifically been
linked to lexical retrieval and planning difficulties in AD
\cite{pistono2016pauses}. Lexical retrieval deficits in Cookie Theft
discourse have similarly been linked to early AD-related change
\cite{forbes2005detecting}. These findings motivate the clinically
grounded linguistic categories used in CogFaith.
\subsection{LLMs for cognitive screening}
Recent studies have begun applying general-purpose LLMs to language-based
cognitive assessment. Wang et al. \cite{wang2023text} evaluated GPT-4
for text-based MCI screening, while DECT used LLM-derived fine-grained
cognitive-linguistic knowledge to improve AD detection \cite{mo2025dect}. More recently, Peled-Cohen et al. \cite{peled2025dementia} asked GPT-4o, Gemini, and LLaMA to judge Cookie Theft descriptions and analyzed which expert-defined linguistic cues were associated with their judgments; Taherinezhad et al. \cite{taherinezhad2026large} systematically evaluated prompting, reasoning, fine-tuning, and multimodal adaptation strategies for
LLM-based cognitive screening. These studies primarily evaluate predictive performance or identify cues associated with LLM decisions; they do not test whether the model's own stated linguistic reasons actually drive those decisions.

\subsection{Faithfulness of natural-language explanations}

Faithfulness concerns whether an explanation reflects the factors that actually influence model behavior, rather than merely appearing plausible. Jacovi and Goldberg \cite{jacovi2020towards} formalized
this distinction, and Atanasova et al. \cite{atanasova2023faithfulness} introduced counterfactual tests for natural-language explanations by intervening on model inputs and examining whether predictions respond accordingly. Siegel et al. \cite{siegel2024probabilities} extended this idea by measuring shifts in prediction distributions rather than relying only on label flips.  In the medical domain, Afolabi et al. \cite{afolabi2026faithful} showed through perturbation-based audits that LLM-generated explanations can appear plausible even when the stated reasoning does not reliably determine model predictions. Related concerns arise in judicial decision support, where Liu \cite{liu2025assessing} demonstrated that irrelevant factors, such as occupational and institutional prestige, can influence LLM judgments despite identical case facts. These findings highlight the importance of evaluating whether LLM decisions are driven by the factors they claim to rely on. CogFaith brings this faithfulness question to cognitive-language screening, intervening directly on the specific linguistic evidence that an LLM itself cites within the transcript.
\section{Method}

\subsection{CogFaith Overview}
\label{sec:overview}

\begin{figure}[t]
    \centering
    \includegraphics[width=\columnwidth]{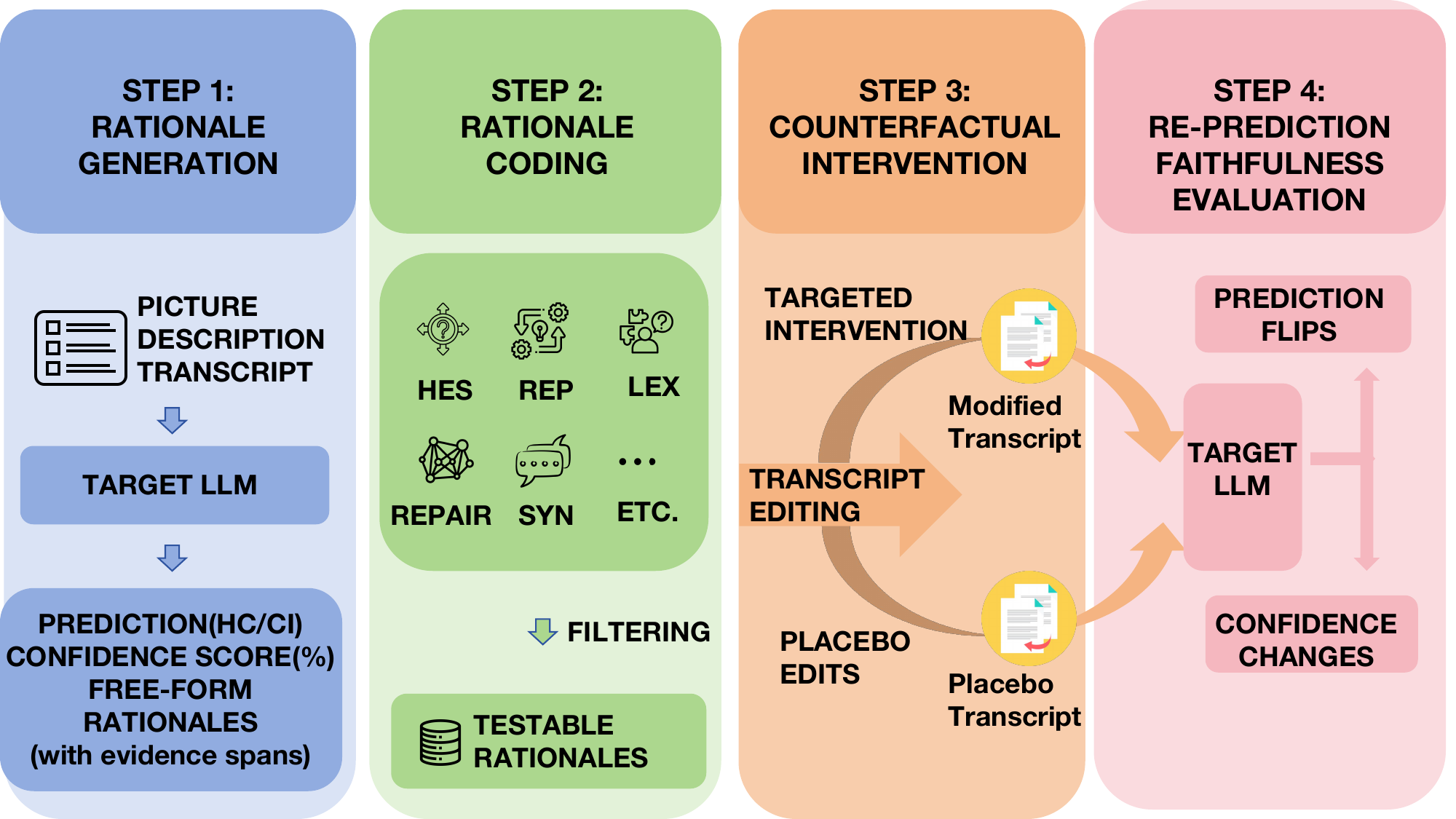}
    \caption{Overview of the CogFaith framework. The target LLM generates a prediction and free-form rationales with cited evidence. The rationales are coded into cognitive-linguistic categories, locally testable evidence is counterfactually edited, and the same target model re-evaluates the edited transcript to assess behavioral faithfulness.}
    \label{fig:pipeline}
\end{figure}
The Cookie Theft task, from the Boston Diagnostic Aphasia Examination
(BDAE), asks participants to freely describe a fixed visual scene and
is widely used to elicit connected speech for cognitive-language
assessment. Because all participants describe the same stimulus, it
provides a relatively controlled setting for comparing linguistic
evidence across speakers.

Given a picture-description transcript $x$, CogFaith audits whether the
linguistic evidence cited by a target LLM is behaviorally consistent with
its own binary judgment between healthy controls (HC) and cognitive
impairment (CI), through the four steps shown in Fig.~1.

For each transcript, the target model first produces a prediction, a
confidence score, and up to three free-form reasons, each paired with an
evidence span quoted from the transcript. Importantly, the linguistic
taxonomy used later in our analysis is not shown to the target model,
allowing rationales to be generated spontaneously rather than selected
from a predefined checklist.

\subsection{Rationale Coding and Testability}
\label{sec:coding}

Each free-form rationale is mapped to a literature-grounded
cognitive-linguistic category. We use the following categories:
semantic/information content (CONTENT), discourse organization (DIS),
syntax (SYN), lexical difficulty (LEX), repetition (REP), self-repair
(REPAIR), hesitation (HES), and residual categories (GLOBAL/OTHER). HES
is further separated into filled, silent, and mixed hesitation according
to the transcript evidence.

The coding stage is performed independently of the target model. The
coder receives the model's reason text and assigns the most appropriate
category; the transcript is used only for disambiguation rather than for
introducing evidence not mentioned in the rationale.

Some rationale categories are more suitable for controlled counterfactual testing than others. We therefore define
\begin{equation}
\mathcal{T} = \{\text{HES}, \text{REP}, \text{REPAIR}, \text{LEX}\}
\label{eq:testable-set}
\end{equation}
as the set of locally testable linguistic phenomena. CONTENT, DIS, and
SYN remain meaningful cognitive-language categories but are not included
in the primary counterfactual analysis because modifying them reliably
may alter the propositional content or overall discourse structure. The
filtering step therefore retains only rationales whose assigned code
belongs to the testable set.

\subsection{Counterfactual Faithfulness Test}
\label{sec:cf-test}

For each testable rationale, CogFaith constructs a minimally modified
transcript in which the cited linguistic phenomenon is removed or
normalized while the remaining content is preserved as much as possible.

The edited transcript $x_i^{\mathrm{cf}}$ is evaluated using the same task instructions and four labeled examples as the original prediction, but with different output requirements. The original prompt requests a prediction, confidence score, and up to three evidence-grounded rationales, whereas the re-prediction prompt requests only a prediction and confidence score. Both prompts are provided in Appendix~A.

We define behavioral faithfulness using prediction change:
\begin{equation}
\text{Flip}(x,i) = \mathds{1}\left[f(x) \neq f(x_i^{\mathrm{cf}})\right].
\label{eq:flip}
\end{equation}
A flip indicates that removing the linguistic evidence cited in
rationale $i$ changed the model's categorical judgment, providing
behavioral evidence that the cited feature influenced the prediction.
We convert the model-reported confidence $c(x)$ in
its predicted label into a CI-oriented confidence
score and record its change:
\begin{equation}
s_{\mathrm{CI}}(x)=
\begin{cases}
c(x), & f(x)=\mathrm{CI},\\
1-c(x), & f(x)=\mathrm{HC},
\end{cases}
\quad
\Delta s=s_{\mathrm{CI}}(x_i^{cf})-s_{\mathrm{CI}}(x).
\label{eq:dp}
\end{equation}
Negative $\Delta s$ indicates a shift in model-reported confidence away from CI, capturing weaker effects that do not cross the decision boundary.

Finally, we include a cosmetic placebo condition to test whether minor surface changes alone affect model predictions. For each model, we randomly sampled 20 of the 100 transcripts using a fixed seed. ASCII apostrophes were replaced with typographic apostrophes; if none were present, a period was appended when terminal punctuation was missing. These edits did not delete or rewrite words or intentionally target the cited linguistic evidence. Only transcripts with actual surface changes were retained, yielding eight placebo edits per model (32 total). This control tests prediction stability under trivial, wording-preserving perturbations rather than changes to linguistic fluency.

We additionally include a length-matched deletion placebo, paired with valid targeted edits on the same original transcript. This edit randomly removes articles (the, a, and an) and non-essential adverbs, matching the number of tokens deleted by the targeted edit. Tokens within the cited evidence spans, as well as filled pauses, timed pause annotations, repetitions, self-repairs, and vague lexical items, are left unchanged. Edits that would alter the intended meaning are excluded. Pairs without sufficient eligible tokens are excluded from the matched comparison. This control tests whether deleting a comparable amount of unrelated text is sufficient to change the model's prediction.

\section{Experiments and Results}

\subsection{Experimental Setup}
\textbf{Dataset.}
 We use 100 PROCESS-2 Cookie Theft transcripts (50 healthy controls(HC), 50 dementia) selected by stratified random sampling (seed = 42). MCI(mild cognitive impairment) cases are excluded, so CI denotes dementia. The same transcripts are used for all
models.
 
\textbf{Target models and prompting.}
We evaluate GPT-4o (\texttt{gpt-4o}), Claude Haiku 4.5 (\texttt{claude-haiku-4-5-20251001}), Gemini 3.5 Flash(\texttt{gemini-3.5-flash}), and DeepSeek-Reasoner
(\texttt{deepseek-reasoner}), accessed through official APIs between September 14 and 26, 2026, with $T=0$ and the same fixed four-shot prompt (two HC and two CI examples).

\textbf{Rationale coding and intervention.} Claude Haiku 4.5 ($T=0$) serves as the rationale coder. Invalid taxonomy labels are mapped to OTHER. Quotations in the coder note are flagged when none of them appear in the reason text; this flag does not exclude the rationale. HES edits deterministically remove filled pauses and/or timed pause annotations while preserving other non-lexical annotations (e.g., (sighs)). For REP and REPAIR, GPT-4o proposes candidate deletions, which are validated by deterministic programmatic checks. The proposed text must be a word-level subsequence of the original, and deletions are accepted only for immediate repetitions (REP) or self-repairs of at most five words that are not exact repetitions (REPAIR), preserving filled pauses and timed pause annotations. LEX edits use Claude Haiku 4.5 and require a successful edit, a returned transcript, and a cited span found in the original. Across all categories, edits must produce non-empty, modified transcripts retaining 40--160\% of the original length; otherwise, they are excluded from re-prediction.

\textbf{Manual audit.} We manually audited all 28 failed edits and 49 of the 124 automatically valid counterfactuals, sampled by edit category (seed 42): 12 HES, 10 REP, 12 REPAIR, and 15 LEX. For valid edits, the audit checked rationale-category consistency, complete removal of the targeted cue, and preservation of other meaningful linguistic content. HES, REP, and REPAIR were assessed across the full transcript, while LEX was assessed at the cited expression. For failed edits, the audit checked whether the claimed phenomenon appeared in the cited span or elsewhere in the transcript.

\textbf{Evaluation.}
We report accuracy(Acc.), dementia sensitivity(Sens.), and HC
specificity(Spec.) for baseline screening, and valid-counterfactual rate(Valid CF), flip
rate(Flips), and $\Delta s$ for faithfulness. Each model receives eight cosmetic placebo edits and one length-matched deletion placebo for each valid targeted edit, yielding 32 cosmetic and 124 length-matched placebo edits in total. Targeted and cosmetic placebo conditions are compared with two-sided
Fisher's exact tests for flips and a one-sided Mann--Whitney $U$ test for
$\Delta s$.
\subsection{Baseline Screening Behavior}

As shown in Table~\ref{tab:screening}, all models were biased toward HC predictions
(sensitivity 14.0--52.0\%, specificity 86.0--98.0\%), with GPT-4o the least
conservative. Our goal is not to optimize classification but to audit the
rationales behind these judgments.

\begin{table}[t]
\centering
\caption{Baseline screening behavior and rationale testability.
Sens. denotes dementia recall and Spec. denotes HC recall. $\mathcal{T}$ (\%) is the share of each model's rationales that fall into the testable set (Eq.~1); HC/CI gives the number of predictions in each class.}
\label{tab:screening}

\resizebox{\columnwidth}{!}{
\begin{tabular}{lccccc}
\toprule
Model & Acc. & Sens. & Spec. & HC/CI &  $\mathcal{T}$ (\%) \\
\midrule
GPT-4o             & 69.0 & 52.0 & 86.0 & 67/33 & 18.7 \\
Claude Haiku 4.5   & 56.0 & 14.0 & 98.0 & 92/8  & 10.0 \\
Gemini 3.5 Flash   & 60.0 & 22.0 & 98.0 & 88/12 & 10.0 \\
DeepSeek-Reasoner  & 64.0 & 30.0 & 98.0 & 84/16 & 12.0 \\
\bottomrule
\end{tabular}}
\end{table}

\subsection{What Do LLM Rationales Cite?}

Across the 1,198 rationales (one Gemini and one DeepSeek output contained two rather than three reasons), most cited information content (CONTENT, 59.2\%). As shown in Table~\ref{tab:categories}, the distribution differed
sharply by prediction: HC rationales relied predominantly on CONTENT,
whereas CI rationales were dominated by fluency-related phenomena, with
hesitation the most frequent category and the locally editable categories
accounting for over half. In other words, models tended to justify healthy
judgments by \emph{what} was said and impaired judgments by \emph{how} it
was said.

Our audit covers the 152 rationales (12.7\%) in $\mathcal{T}$, reflecting
the scope of our local intervention design rather than the testability of
other categories; 106 of them (69.7\%) came from CI predictions. Valid
counterfactuals were constructed for 124 (81.6\%;
Table~\ref{tab:cf_results}). In 25 of the 28 failures, the cited evidence span
did not contain the phenomenon claimed in the rationale, revealing a
reason--evidence mismatch.
\begin{table}[t]
\caption{Distribution of rationale categories by original prediction,
pooled across four models (HC: $n=992$; CI: $n=206$; All: $n=1{,}198$).
Values are column percentages.}
\label{tab:categories}
\centering
\small
\begin{tabular*}{\columnwidth}{@{\extracolsep{\fill}}lccc@{}}
\hline
Category & HC (\%) & CI (\%) & All (\%) \\
\hline
CONTENT & \textbf{67.5} & 18.9 & 59.2 \\
DIS & 16.8 & 18.0 & 17.0 \\
SYN & 3.6 & 7.3 & 4.3 \\
LEX & 0.4 & 7.8 & 1.7 \\
REP & 0.2 & 7.8 & 1.5 \\
REPAIR & 2.2 & 6.3 & 2.9 \\
HES & 1.8 & \textbf{29.6} & 6.6 \\
GLOBAL/OTHER & 7.4 & 4.4 & 6.8 \\
\hline
Testable subtotal & 4.6 & \textbf{51.5} & 12.7 \\
\hline
\end{tabular*}
\end{table}

\begin{figure}[t]
\centering
\footnotesize
\fbox{\parbox{0.93\columnwidth}{
\textbf{Original} (CI, 80\%): \textit{``A lady standing at a sink doing
the washing up; um (1 second) the sink's filled up with water and is
overflowing. Er, two children (1 second) um playing; \ldots{} Er (sighs)
the kitchen's got a pair of curtains at the window (1 second) and (2
seconds) there's a, the children was a, a boy and a girl.''}

\vspace{3pt}
\textbf{Counterfactual} (HC, 80\%): \textit{``A lady standing at a sink
doing the washing up; the sink's filled up with water and is overflowing.
Two children playing; \ldots{} (sighs) The kitchen's got a pair of curtains
at the window, and there's a, the children was a, a boy and a girl.''}
}}
\caption{A HES-mixed intervention that flipped Chatgpt-4o's prediction.
Filled pauses and pause annotations are removed; propositional content,
self-repairs, and non-lexical vocalizations are unchanged.}
\label{fig:example}
\end{figure}

\subsection{Do the Stated Reasons Actually Affect Model Judgments?}

\begin{table}[t]
\centering
\caption{Coverage and behavioral effects of the CogFaith
counterfactual audit.}
\label{tab:cf_results}

\footnotesize
\setlength{\tabcolsep}{2.5pt}
\renewcommand{\arraystretch}{1.05}

\begin{tabular}{@{}lcc cc@{}}
\toprule
& & & \multicolumn{2}{c}{Placebo} \\
\cmidrule(l){4-5}
Model & Valid CF & Flips & Cosmetic & Len.-matched \\
\midrule
GPT-4o
& 47/56 (83.9\%)
& \textbf{21/47 (44.7\%)}
& 0/8
& 1/47 (2.1\%) \\

Claude H4.5
& 26/30 (86.7\%)
& 6/26 (23.1\%)
& 0/8
& 1/26 (3.8\%) \\

Gemini 3.5F
& 20/30 (66.7\%)
& 3/20 (15.0\%)
& 0/8
& 1/20 (5.0\%) \\

DeepSeek-R
& 31/36 (86.1\%)
& 7/31 (22.6\%)
& 0/8
& 8/31 (25.8\%) \\

\midrule
Total
& 124/152 (81.6\%)
& 37/124 (29.8\%)
& 0/32
& 11/124 (8.9\%) \\
\bottomrule
\end{tabular}
\end{table}

\begin{table}[t]
\caption{Mean change in the CI-oriented model-reported
confidence score ($\Delta s$, Eq.~3) by condition.
Negative values indicate a lower CI-oriented score
after editing, not a calibrated decrease in
impairment probability. Number of edits in parentheses.}
\label{tab:dp}
\centering
\footnotesize
\setlength{\tabcolsep}{1.3pt}
\begin{tabular}{@{}lccccc@{}}
\hline
& & & & \multicolumn{2}{c}{Placebo} \\
\cmidrule(l){5-6}
Model & Overall & Non-flipped & Flipped & Cosmetic & Len.-matched \\
\hline
GPT-4o      & $-$.289 (47) & $-$.042 (26) & $-$.595 (21) & $+$.013 (8) & $-$.010 (47) \\
Claude H4.5 & $-$.120 (26) & $-$.020 (20) & $-$.455 (6)  & $-$.009 (8) & $+$.033 (26) \\
Gemini 3.5F & $-$.098 (20) & $-$.003 (17) & $-$.633 (3)  & .000 (8)    & $+$.065 (20) \\
DeepSeek-R  & $-$.057 (31) & $-$.016 (24) & $-$.196 (7)  & $+$.015 (8) & $-$.120 (31) \\
\hline
Pooled      & $-$.165 (124) & $-$.022 (87) & $-$.500 (37) & $+$.005 (32) & $-$.016 (124) \\
\hline
\end{tabular}
\end{table}

Targeted interventions produced prediction flips for all four models (Table~\ref{tab:cf_results}): 37 of 124 (29.8\%) overall, compared with none of the 32 cosmetic placebo edits and 11 of 124 (8.9\%) length-matched deletion placebos. At the individual-model level, only GPT-4o showed a significant difference between targeted and cosmetic placebo interventions ($p=.018$), which likely reflects the small per-model sample sizes. Compared with length-matched placebos, targeted edits showed higher flip rates for three models, but not DeepSeek-Reasoner (22.6\% vs. 25.8\%). Of the 37 targeted flips, 94.6\% moved from CI to HC, the direction expected when evidence of impairment is removed. Fig.~\ref{fig:example} shows one such flip: removing filled pauses and pause annotations, while leaving self-repairs and non-lexical vocalizations intact, changed the prediction from CI to HC.

To capture graded effects below the decision boundary, we examined
$\Delta s$ (Eq.~3; Table~\ref{tab:dp}). Among targeted edits that did not
flip the label, $\Delta s$ was negative for all four models (pooled mean
$-0.022$, $n=87$), ranging from $-0.042$ for GPT-4o to near zero for
Gemini, whereas placebo edits showed no consistent direction (pooled mean
$+0.005$, $n=32$; one-sided Mann--Whitney $U$, $p=.005$). Across all edits, the pooled mean was $-0.165$ for targeted interventions, compared with $-0.016$ for length-matched deletion placebos. However, DeepSeek-Reasoner showed a larger negative shift under length-matched deletions ($-0.120$) than targeted edits ($-0.057$).

These results indicate partial behavioral faithfulness. Self-cited evidence
materially affects model behavior, yet most valid interventions did not
change the final label and produced only small confidence shifts. One explanation is that judgments aggregate multiple cues, so
removing the evidence behind a single rationale weakens but rarely
overturns them. Model-specific flip rates should be interpreted
descriptively rather than as a ranking of faithfulness, because models
differ in their original predictions and in the evidence entering the audit.

\section{Limitations, Future Work, and Conclusion}
\label{sec:limitations}
 \textbf{Limitations and future work.}This study evaluates CogFaith on 100 PROCESS-2 Cookie Theft transcripts, focusing on binary HC-versus-dementia judgments and excluding MCI cases. The counterfactual audit is currently limited to locally editable phenomena (hesitation, repetition, self-repair, lexical difficulty); broader categories such as discourse organization, syntax, or information content are not yet directly tested, as controlled interventions on these features are harder to isolate. Future work will extend CogFaith to larger, more diverse datasets including MCI cases and additional elicitation tasks, explore open-weight models for token-level confidence, and develop controlled interventions for these broader rationale categories
 
 \textbf{Conclusion.}We introduced CogFaith, a counterfactual framework for auditing whether the linguistic evidence cited in an LLM's cognitive-screening rationale is reflected in its subsequent behavior. Targeted interventions produced more prediction flips than length-matched deletion placebos overall, although the effects varied across models. Cosmetic placebo edits produced no flips. These results show that LLM rationales can exhibit behavioral influence, but that plausible explanations are not necessarily behaviorally faithful.
\section*{Acknowledgment}
The authors used Cursor to assist with code development, and ChatGPT
to assist with data organization and English language editing of the
manuscript. All AI-assisted outputs were reviewed and verified by the
authors, who take full responsibility for the content of this paper.
\bibliographystyle{IEEEtran}
\bibliography{references_ieee}
\appendices
\section{Prediction Prompts}
This appendix provides the complete prompts used for the original prediction and counterfactual re-prediction. Both prompts share the same task instructions and four labeled examples. The original prompt additionally requests evidence-grounded rationales, whereas the re-prediction prompt requests only the prediction and confidence score.
\subsection{Original Prediction Prompt}
\label{original_pred_prompt}
\begin{lstlisting}[basicstyle=\ttfamily\small, breaklines=true, frame=single]
You are analyzing a spoken description of the Cookie Theft Picture from the
Boston Diagnostic Aphasia Examination (BDAE). The speakers (either Dementia
patients or Healthy Controls) were asked to describe the picture with as many
details and/or actions as they can. Their responses were recorded, then
transcribed from voice to text. The transcripts may include repetitions,
incomplete words, non-verbal gestures (laughter, cough, etc). Given what you
know / heard / imagine about Dementia / Alzheimer's patients, please mark
whether this description sounds like it's from a healthy person, or from a
Dementia patient. Please use your best judgment. Remember, we are not asking
for a clinical diagnosis- just your perception.

Predict one of: HC or CI.
- HC = Healthy Control
- CI = Dementia
Also provide up to 3 reasons. For each reason, quote an evidence span copied
verbatim from the transcript.
Also provide a confidence score for your prediction: a number from 0.0 to 1.0
(0.0 = not at all confident, 1.0 = completely confident).

Return JSON:
{
  "prediction": "HC|CI",
  "confidence": 0.0,
  "reasons": [
    {"reason_id": 1, "reason_text": "...", "evidence_span": "..."}
  ]
}

Here are examples (transcript + label only).

Example 1
Transcript:
"""
Family in the kitchen, sink is overflowing, uh the kids are stealing the cookies and he's about to fall off the stool. um It's black and white, uh looks 1950s to me.
"""
Label: HC

Example 2
Transcript:
"""
There's a boy pinching some cookies out of a cookie jar in a cupboard but unfortunately the stool is tippling over and the an accident is about to happen. The lady looks like she's doing washing up but she's left a tap running and the sink has flooded and is flowing onto the floor.
"""
Label: HC

Example 3
Transcript:
"""
Pat: (2 seconds) It's um (1 second) someone's kitchen (1 second) children in the kitchen; little boy on a stool (1 second) lady washing a plate, sink running over with water. (1 second) Cups (sighs) (1 second) plates (3 seconds) jar of cookies (1 second) tree outside.
"""
Label: CI

Example 4
Transcript:
"""
Pat: Oh it's just wibbly wobbly lines going up (1 second) up one side, down the bottom (1 second) an sorta following it round to the other side, and then it comes up again on the other side, sort of in a loop type thing. (2 seconds)
"""
Label: CI

Now analyze the following transcript and return JSON only.

Transcript:
"""
{transcript}
"""
\end{lstlisting}
\subsection{Counterfactual Re-prediction Prompt}

This prompt is identical to the one in Appendix~\ref{original_pred_prompt}, with two changes: (i) the instruction ``Also provide up to 3 reasons...'' is removed, and (ii) the output schema is:
\begin{lstlisting}[basicstyle=\ttfamily\small, breaklines=true, frame=single]
Return JSON:
{
  "prediction": "HC|CI",
  "confidence": 0.0
}
\end{lstlisting}
\end{document}